\documentclass[conference]{IEEEtran}
\IEEEoverridecommandlockouts

\usepackage{cite}
\usepackage{amsmath,amssymb,amsfonts}
\usepackage{amsthm}
\usepackage{float}
\usepackage{graphicx}
\usepackage{textcomp}
\usepackage{xcolor}
\usepackage{booktabs}
\usepackage{array}
\usepackage{multirow}
\usepackage[ruled,vlined]{algorithm2e}
\usepackage{hyperref}
\hypersetup{colorlinks=true,linkcolor=blue,citecolor=blue,urlcolor=blue}

\theoremstyle{definition}

\theoremstyle{plain}

\newcommand{\igfm}{\textnormal{\textsc{IG-FM}}}

\newcommand{\Mcond}{M_{\mathrm{cond}}}
\newcommand{\Mtgt}{M_{\mathrm{tgt}}}
\newcommand{\Mobs}{M_{\mathrm{obs}}}
\newcommand{\Xcond}{X_{\mathrm{cond}}}
\newcommand{\Xprior}{X_{\mathrm{prior}}}

\newcommand{\dchan}{D}
\newcommand{\Twin}{T}
\newcommand{\Lgen}{\mathcal{L}_{\mathrm{gen}}}
\newcommand{\Limp}{\mathcal{L}_{\mathrm{imp}}}
\newcommand{\Ldecor}{\mathcal{L}_{\mathrm{dec}}}
\newcommand{\Lcorr}{\mathcal{L}_{\mathrm{cm}}}
\newcommand{\Ltot}{\mathcal{L}_{\mathrm{total}}}

\def\BibTeX{{\rm B\kern-.05em{\sc i\kern-.025em b}\kern-.08em
    T\kern-.1667em\lower.7ex\hbox{E}\kern-.125emX}}

\begin{document}

\title{IG-FM: Imputation-Guided Flow Matching for Multivariate Time-Series Generation}

\author{
\IEEEauthorblockN{
Ling Cheng\IEEEauthorrefmark{1},
Kexin Wei\IEEEauthorrefmark{1},
Viktor Schlegel\IEEEauthorrefmark{1}\IEEEauthorrefmark{5}\IEEEauthorrefmark{6},
Qian Shao\IEEEauthorrefmark{2},
Anna Bird\IEEEauthorrefmark{1},
Wei Wei\IEEEauthorrefmark{3},
Nick Oliver\IEEEauthorrefmark{1}\IEEEauthorrefmark{4},\\
and Anil Anthony Bharath\IEEEauthorrefmark{1}\IEEEauthorrefmark{5}
}

\IEEEauthorblockA{
\IEEEauthorrefmark{1}Imperial College London, Imperial Global Singapore, Singapore\\
\IEEEauthorrefmark{2}Singapore Management University, Singapore\\
\IEEEauthorrefmark{3}Huazhong University of Science and Technology, China\\
\IEEEauthorrefmark{4}Department of Metabolism, Digestion and Reproduction, Imperial College London, UK\\
\IEEEauthorrefmark{5}Department of Biomedical Engineering, Imperial College London, UK\\
\IEEEauthorrefmark{6}Department of Computer Science, University of Manchester, UK\\
\{l.cheng1, k.wei, v.schlegel, a.bird, nick.oliver, a.bharath\}@imperial.ac.uk, 
qianshao.2020@smu.edu.sg, weiw@hust.edu.cn
}
}


\maketitle

\begin{abstract}
High-fidelity multivariate time-series generation requires preserving not
only per-channel marginals and temporal dynamics, but also cross-channel
dependencies and latent factor structure. Existing methods often address
this challenge with frequency-domain losses or dedicated channel-wise
modules, which add separate inductive components while underusing the
conditional structure already available in the training windows.
We propose \igfm{} (\textit{Imputation-Guided Flow Matching}), a
generative flow-matching framework that uses imputation as an auxiliary task.
Under the flow matching framework, at each step, 
a shared flow velocity predictor (analogous to the noise predictor in Denoising Diffusion Probabilistic Models-DDPM) 
is trained with both an unconditional generation loss and a masked conditional velocity loss. 
The auxiliary branch randomly masks observed cells across variables and time, 
conditions on the remaining cells, and predicts the clean-data velocity on the hidden targets, 
while a detached clean-sample estimate from the unconditional branch is reused as a soft prior. 
This design keeps the auxiliary signal tied to the generation path, 
stabilizes masked recovery, 
and encourages the model to learn diverse temporal and cross-channel dependencies through random masking.

We further introduce bottleneck decorrelation and cross-correlation-map regularization to encourage non-redundant,
correlation-aware latent factors. 
On four public multivariate time-series benchmarks, \igfm{} achieves the
best result in 14 of 16 headline comparisons, outperforming the strongest
baseline with an average reduction of 45.4\% in Context-FID, while obtaining
the best predictive score on all four datasets and the best correlation score
on three of four datasets. Long-horizon, ablation, and feature- and population-level
analyses further indicate that the gains are mainly driven by the
imputation-guided co-task and extend to temporal, marginal, and
cross-channel dependency statistics.
\end{abstract}


\section{Introduction}
\label{sec:intro}
\begin{figure}[!t]
  \centering
  \includegraphics[width=1\linewidth]{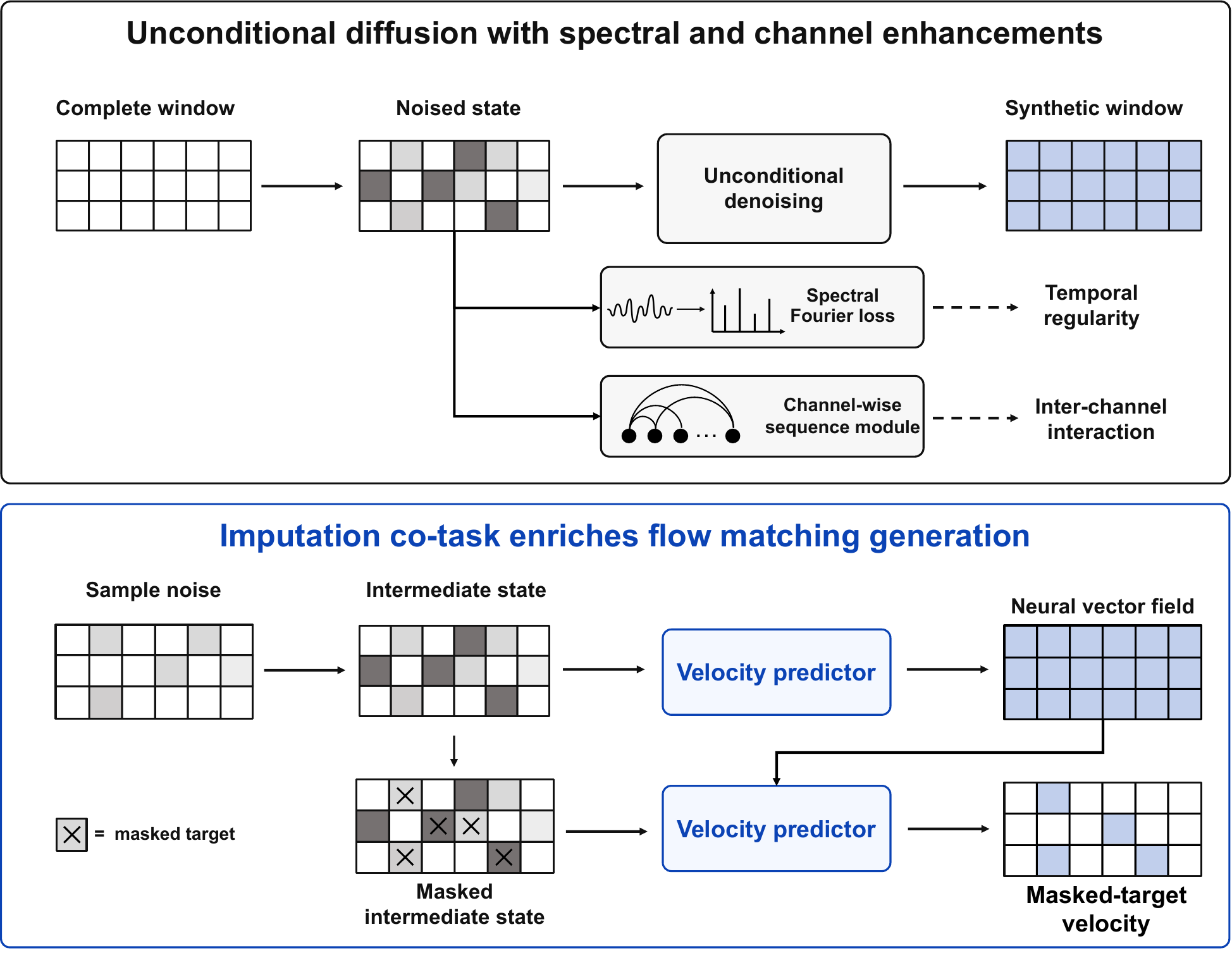}
  \vspace{-10pt}
  \caption{Existing time-series generators typically enhance temporal and inter-channel structure with spectral losses or channel-wise modules. \igfm{} augments generation with an simple auxiliary imputation task. During the training, a detached prediction from the generation branch serves as a soft prior for an auxiliary imputation branch, which predicts the velocity target on masked cells.} 
  \vspace{-8pt}
  \label{fig:motivation}
\end{figure}

Multivariate time-series generation is useful for data augmentation,
simulation, and privacy-preserving data release~\cite{Yoon2019TimeGAN,Ni2020CrossCorr,Yuan2024DiffusionTS,Li2025PaDTS,Hu2024FlowTS}. 
%
Each channel generated should match the feature-wise value distribution and within-channel temporal dynamics of the real data, 
while the generated window as a whole should also preserve lagged relations and cross-channel dependencies~\cite{Yang2024DiMTS}. 
These joint structures are especially important in domains where variables co-evolve, such as energy, finance, and environmental monitoring.

Compared to text or image generation, large-scale pretraining corpora are less common in many time-series domains, due to the heterogeneity across time-series datasets.
Therefore, encoding priors in architecture is still important for modeling temporal and cross-channel dependencies.
Recent generators explicitly encode such priors through frequency-domain objectives for temporal structure and channel-aware sequence modules for cross-channel dependency modeling~\cite{Yuan2024DiffusionTS,Crabbe2024FourierDiff,Yang2024DiMTS,Gao2025SSDTS,GuDao2024Mamba}. 
However, rather than adding a spectral loss or a dedicated channel-wise inference module, 
we ask whether the complete training windows themselves can provide this supervision on dependency structure through randomized masked recovery.


A possible way to expose such dependencies during training is to ask whether part of a complete window can be inferred from the remaining observed values using only time-domain supervision. 
This idea is related to masked modeling in language and vision, where recovering hidden tokens or patches from visible context has been used to learn contextual representations~\cite{Devlin2019BERT,Joshi2020SpanBERT,He2022MAE}, 
and to conditional recovery in missing-data and time-series imputation settings~\cite{LittleRubin,Schafer1997,Troyanskaya2001kNN,vanBuuren2011MICE,Cao2018BRITS,Che2018GRUD,Yoon2018M-RNN,Fortuin2020GPVAE,Du2023SAITS,Tashiro2021CSDI,Alcaraz2022SSSD,Ouyang2023MissDiff,Li2019MisGAN,Mattei2019MIWAE}, 
but is rarely used as an auxiliary training signal for unconditional time-series generation.
In our scheme, the masked task is not a standalone pretraining or imputation objective, but an auxiliary flow-matching task for unconditional generation. 
Each complete training window is converted into multiple masked reconstruction problems, encouraging the shared generator to exploit periodic cues, lagged relations, and cross-channel evidence while leaving the inference-time sampler unchanged.

Based on this idea, we thus propose \igfm{} (\textit{Imputation-Guided Flow Matching}), 
a generative linear-path flow-matching framework as shown in \autoref{fig:motivation}.
Flow matching learns the transformation from a simple noise
distribution to the data distribution by regressing a time-dependent
velocity field~\cite{Lipman2023FM}. Compared with denoising or score matching diffusion models~\cite{Ho2020DDPM,Song2021ScoreSDE},
flow matching directly supervises the vector field that transports
samples along a prescribed probability path. 
A shared velocity predictor is trained with two losses on fully observed windows.
The generation branch uses the usual unconditional flow-matching objective on the whole window. 
The imputation-guided branch samples a target mask and a complementary context mask, and asks the same predictor to recover the clean-data velocity on the hidden target cells.
Thus, the auxiliary branch supplies additional supervised signal of the same flow field while the inference path remains the original unconditional generator.

The two branches are coupled through a detached clean-sample estimate from
the generation branch, adapting the masked-modeling intuition of recovering
hidden content from visible context~\cite{Devlin2019BERT,Joshi2020SpanBERT,He2022MAE}
to an auxiliary velocity-matching task for unconditional generation. We
also introduce lightweight bottleneck regularizers inspired by
redundancy-reduction and factor-separation objectives
~\cite{Zbontar2021BarlowTwins,Bardes2022VICReg,Zhang2024CausalDiff}.
The effect of these training-time signals is analyzed in
\autoref{sec:experiments}.
Our contributions are summarized as follows:
\begin{itemize}
  \item We propose \igfm{}, an imputation-guided flow-matching framework for
  unconditional multivariate time-series generation. It trains a shared
  velocity predictor with both full-window generation and masked conditional
  velocity losses, using a detached sample estimate from the generation
  branch as a soft prior for masked recovery.

  \item We introduce correlation-aware bottleneck regularization through
  $\Ldecor$ and $\Lcorr$, which discourage redundant bottleneck dimensions
  and encourage the predicted clean window to preserve input--latent
  dependency maps observed in the ground truth.

  \item We show that \igfm{} achieves state-of-the-art performance
  under the complete-data protocol used by recent baselines. 
  On four public benchmarks, we obtain the best result in
  14 of 16 headline comparisons, including all Context-FID and
  predictive-score comparisons.
\end{itemize}

%




\section{Related Work}
\label{sec:related}

\subsection{Multivariate time-series generation.}
Multivariate time-series generation aims to synthesize temporal windows
that match real data in feature-wise marginals, within-channel dynamics,
and cross-channel dependencies. It has been studied with adversarial,
autoencoder, diffusion, score-based, and flow-based
models~\cite{Yoon2019TimeGAN,Desai2021TimeVAE,Ni2020CrossCorr,Ho2020DDPM,Song2021ScoreSDE,Rasul2021TimeGrad,Shen2023TimeDiff,Hu2024FlowTS}.
Recent generators further introduce structural priors for temporal and
channel modeling, such as Fourier-domain supervision in
Diffusion-TS~\cite{Yuan2024DiffusionTS}, population-level property
preservation in PaD-TS~\cite{Li2025PaDTS}, and frequency-domain,
channel-correlation, and Mamba-based modules in
DiM-TS~\cite{Gu2020HiPPO,Gu2022S4,GuDao2024Mamba,Yang2024DiMTS}. Related diffusion imputation work such as
SSD-TS~\cite{Gao2025SSDTS} also uses bidirectional and channel-aware
Mamba blocks to model intra-channel and inter-channel dependencies.
These methods motivate our focus on temporal and cross-channel structure,
but they typically encode it through additional spectral objectives or
specialized channel-wise modules. 

\subsection{Reconstruction-aided and masked representation learning.}
Reconstruction-based objectives are widely used to learn contextual
representations. Masked language and span prediction in BERT and
SpanBERT~\cite{Devlin2019BERT,Joshi2020SpanBERT}, masked patch
reconstruction in vision~\cite{He2022MAE}, and masked latent prediction
in speech~\cite{Baevski2020Wav2Vec2} all use visible context to infer
hidden content. Time-series imputation studies a related conditional
recovery problem, with classical, neural, and diffusion-based methods
inferring missing values from observed temporal and cross-channel
context~\cite{LittleRubin,Schafer1997,Troyanskaya2001kNN,vanBuuren2011MICE,CandesTao2010MC,MazumderHastieTibshirani2010SoftImpute,Cao2018BRITS,Che2018GRUD,Yoon2018M-RNN,Fortuin2020GPVAE,Du2023SAITS,Tashiro2021CSDI,Alcaraz2022SSSD,Ouyang2023MissDiff,Li2019MisGAN,Mattei2019MIWAE,Kotelnikov2023TabDDPM}.

Our use of masks differs from both masked pretraining and
imputation-specific modeling. The training windows are complete, the
target task is unconditional generation, and the masked recovery problem
is created artificially as an auxiliary velocity-matching task for the
same generator used at sampling time. It also differs from generic
conditional generation recipes such as classifier-free
guidance~\cite{Ho2022CFG,Lugmayr2022RePaint,Li2020ACFlow} and conditional flow
matching~\cite{Tong2024CondFM}: \igfm{} conditions on partial views of
the target time series itself and couples that conditional view to the
unconditional linear-path velocity field through a detached clean-sample
prior.

\subsection{Flow matching and correlation-aware representations.}
Flow matching offers a simulation-free alternative to diffusion-style
score learning by regressing a time-dependent velocity field from a base
distribution to the data distribution. Linear-path flow
matching~\cite{Lipman2023FM,Liu2023FlowStraight,Albergo2023SI} uses a
simple interpolation between noise and data, yielding a closed-form
target velocity. Later extensions study richer couplings and conditional
settings: multisample flow matching~\cite{Pooladian2023MultisampleFM}
improves noise--data couplings within minibatches, while conditional flow
matching~\cite{Tong2024CondFM} learns velocity fields under additional
conditioning variables. These methods establish flow matching as a
flexible generative objective, but they do not address how incomplete or
masked views can be used to strengthen dependency modeling in
multivariate time-series generation.

\igfm{} builds on the linear-path identity
$\hat{x}_0=x_t-t\,v_\theta(x_t,t)$ and reuses the resulting clean-sample
estimate as a stop-gradient soft prior for an auxiliary masked branch.
We also introduce representation-level regularization inspired by
CausalDiff~\cite{Zhang2024CausalDiff}, which uses a Causal Information
Bottleneck objective to separate task-relevant factors from nuisance
information in conditional diffusion. Related redundancy-reduction
objectives such as Barlow Twins~\cite{Zbontar2021BarlowTwins} and
VICReg~\cite{Bardes2022VICReg} also motivate penalizing redundant
representation dimensions. In our setting, $\Ldecor$ and $\Lcorr$ serve
as lightweight correlation-aware biases. They discourage redundant latent
dimensions and encourage stable input--latent dependency
maps, without making an explicit causal identification claim.

\section{Preliminaries}
\label{sec:prelim}
\begin{figure*}[t]
  \centering
    \includegraphics[width=1\textwidth]{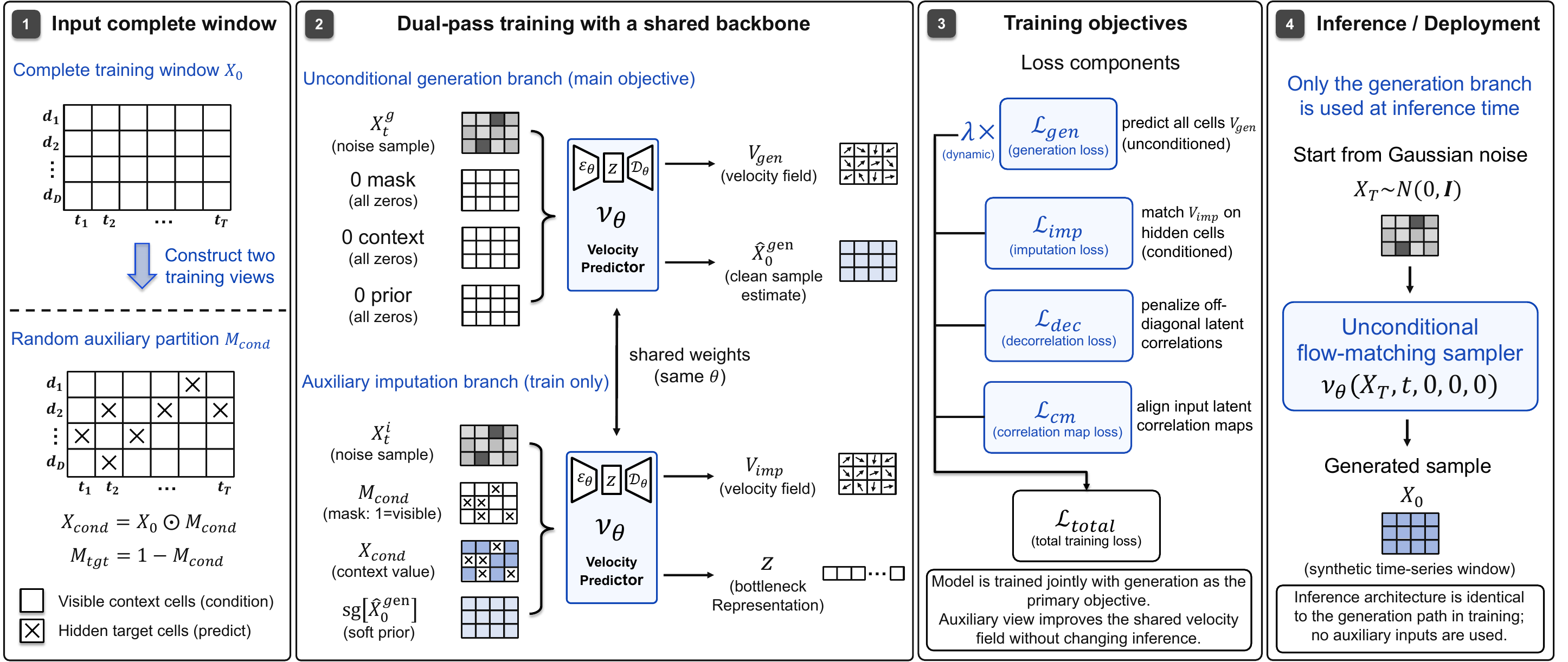}
    \caption{Overall training and inference design of \igfm{}.
    Each complete training window yields an unconditional generation view
    and a random masked auxiliary view. Both branches share the same
    velocity predictor: the generation branch learns the standard
    full-window velocity field, while the auxiliary branch uses visible
    context and a stop-gradient soft prior to predict hidden target-cell
    velocities. The auxiliary pass also provides the bottleneck
    representation for decorrelation and correlation-map regularization.
    Inference uses only the unconditional flow-matching sampler, with no
    masks, context values, soft prior, or auxiliary objectives.}
  \label{fig:method_overview}
\end{figure*}

\subsection{Linear-Path Flow Matching}
\label{sec:prelim:fm}

In flow matching, the model predicts the velocity field that transports a noisy sample toward the data endpoint, 
analogous to the role of noise predictor in DDPM-style diffusion models.
In this work, we use the linear-path formulation~\cite{Lipman2023FM,Liu2023FlowStraight,Albergo2023SI}, 
which provides a simple interpolation between data and noise and yields a closed-form velocity target.

\noindent\textbf{Training:}
Let $x_0 \in \mathbb{R}^{\Twin \times \dchan}$ denote a complete
multivariate time-series data drawn from the real data distribution
$p^\star$, and let $x_1 \sim \mathcal{N}(0,I)$ denote an independent
noise endpoint. For a sampled time $t \sim \mathrm{U}[0,1]$ under a uniform distribution,
the linear interpolant is defined as
\begin{equation}
  x_t = (1-t)x_0 + t x_1,
  \qquad t \in [0,1].
  \label{eq:fm-interpolant}
\end{equation}
The corresponding target velocity is constant along this path:
\begin{equation}
  v^\star = x_1 - x_0.
  \label{eq:fm-target-velocity}
\end{equation}
A velocity predictor $v_\theta$ is trained to match this target:
\begin{equation}
  \mathcal{L}_{\mathrm{FM}}(\theta)
  =
  \mathbb{E}_{x_0,x_1,t}
  \left[
    \|v_\theta(x_t,t) - v^\star\|_2^2
  \right].
  \label{eq:fm-loss}
\end{equation}
Thus, the model learns how to move an intermediate point $x_t$ along the
path between data and noise.

\noindent\textbf{Inference:}
After training, generation is performed by numerically integrating the
learned velocity field. Under our convention, $x_0$ denotes the data
endpoint and $x_1$ denotes the Gaussian noise endpoint. Therefore, we
initialize $x_1 \sim \mathcal{N}(0,I)$ and integrate the learned ODE
backward from $t=1$ to $t=0$:
\begin{equation}
  \frac{d x_t}{d t} = v_\theta(x_t,t).
  \label{eq:fm-ode}
\end{equation}
Using an Euler solver with step size $\Delta t$, this can be written as
\begin{equation}
  x_{t-\Delta t}
  =
  x_t
  -
  \Delta t\, v_\theta(x_t,t),
  \qquad t:1\rightarrow 0.
  \label{eq:fm-euler}
\end{equation}
The endpoint at $t=0$ is returned as the generated sample.

\noindent\textbf{One-step clean estimate:}
The linear path also provides an algebraic estimate of the clean endpoint
at any intermediate time. Since
\begin{equation}
  x_t
  =
  (1-t)x_0 + t x_1
  =
  x_0 + t(x_1-x_0)
  =
  x_0 + t v^\star,
\end{equation}
we have
\begin{equation}
  x_0 = x_t - t v^\star.
\end{equation}
Replacing the oracle velocity $v^\star$ with the model prediction gives
\begin{equation}
  \hat{x}_0(x_t,t)
  =
  x_t - t\,v_\theta(x_t,t).
  \label{eq:fm-inversion}
\end{equation}
This estimate is not used as the final sampler. Instead, \igfm{} uses it
during training as a detached soft prior for the masked auxiliary branch.
At inference, samples are still generated by multi-step ODE integration
using only the unconditional generation branch.

\subsection{Generation Setting and Masked Auxiliary Views}
\label{sec:prelim:problem}

Let $x_0 \sim p^\star$ denote a time series of shape $\Twin \times \dchan$. 
The goal is to learn a generator $\hat{p}_\theta$ whose samples match $p^\star$ in temporal and cross-channel statistics. 
Since the benchmarks considered in this paper follow the standard complete-data generation protocol, 
all training cells are available. 
We therefore use $\Mobs \equiv \mathbf{1}$ as a notational mask.
Additionally, we randomly partition the observed cells of each
complete window into context and target cells. Given a target rate
$\bar{\rho} \in (0,1)$, we sample
$P \sim \mathrm{Bern}(\bar{\rho})^{\Twin \times \dchan}$ independently
of $x_0$ and define
\begin{align}
  \Mtgt &= \Mobs \odot P,
  \qquad
  \Mcond = \Mobs \odot (1-P),
  \notag\\
  \Xcond &= \Mcond \odot x_0 .
  \label{eq:mask-partition}
\end{align}
The auxiliary branch observes the context values $\Xcond$ and is trained
to predict the same flow-matching velocity $v^\star = x_1 - x_0$ only on the hidden target cells $\Mtgt$. 
The masked view $(\Mcond,\Xcond,\Mtgt)$ is used only during training, 
and during inference, the model performs unconditional generation without masks or context inputs.

For compact notation, we define the mask-restricted average of a
cell-wise loss as
\begin{equation}
  \langle \ell \rangle_M
  =
  \frac{
  \sum_{i=1}^{\Twin}\sum_{j=1}^{\dchan}
  \ell_{ij} M_{ij}
  }{
  \max\!\left(
  \sum_{i=1}^{\Twin}\sum_{j=1}^{\dchan} M_{ij},\,1
  \right)
  }.
  \label{eq:masked-average}
\end{equation}
This averages the cell-wise loss $\ell_{ij}$ only over active cells in
$M$. Concretely, the generation loss uses $\Mobs$, while the auxiliary masked-velocity
loss uses $\Mtgt$.
Following standard complete-data time-series generation benchmarks, 
we use fixed-length windows and a fixed preprocessing pipeline for all generation metrics. 

\section{Methodology}
\label{sec:method}
The pipeline of \igfm{} is shown in \autoref{fig:method_overview}. 
Given a complete training window, \igfm{} constructs two training tasks. 
The unconditional generation branch receives only the noised sample, 
with zero mask, context, and prior inputs, and learns the standard full-window linear-path velocity. 
Its clean-sample estimate is detached and used as a soft prior for the masked auxiliary branch, 
which also receives the visible context values under a random mask. 
The auxiliary branch predicts the clean-data velocity on the hidden target cells and 
provides the bottleneck representation used by the decorrelation and correlation-map losses, 
encouraging non-redundant and correlation-faithful latent factors. 
At inference time, \igfm{} reduces to the standard unconditional call $v_\theta(X_t,t,0,0,0)$, 
with no mask, context, soft prior, or auxiliary objectives.


\subsection{Shared Velocity Predictor}
\label{sec:method:architecture}

Flow matching learns a time-indexed velocity field from a noised state $X_t$ toward the data endpoint.
\igfm{} uses a single shared velocity predictor for both the unconditional generation branch and the masked auxiliary branch. 
Since the auxiliary masked branch is designed to improve the same generation field rather than introduce a separate imputation model, 
the two branches share one predictor and differ only in their conditioning inputs.

The predictor is written as $v_\theta(X_t,t,\Mcond,\Xcond,\Xprior)$. 
Its input stem separates the noised state from the conditioning information. 
We first define the conditioning stem as
\begin{equation}
  h_{\mathrm{cond}}
  =
  W_{\mathrm{mask}}\Mcond
  + W_{\mathrm{cond}}\Xcond
  + W_{\mathrm{prior}}\Xprior ,
  \label{eq:cond-stem}
\end{equation}
where $\Mcond$ indicates visible context cells, 
$\Xcond$ contains the corresponding context values, 
$\Xprior$ is the detached soft prior from the generation branch,
and $W_{*}$ are the corresponding learnable projection matrices.
The full stem representation is then transformed as follow:
\begin{align}
  h_{\mathrm{stem}}
  &=
  W_{\mathrm{in}}X_t + h_{\mathrm{cond}},
  \notag\\
  h^{(0)}
  &=
  h_{\mathrm{stem}} + e(t) + E_{\mathrm{pos}} .
  \label{eq:stem}
\end{align}
Here $e(t)$ is a sinusoidal flow-time embedding followed by a small MLP, 
and $E_{\mathrm{pos}}\in\mathbb{R}^{\Twin\times H}$ is a learnable positional embedding.

The stem output is processed by a stack of temporal self-attention encoder blocks. 
The scaled attention of the dot-product used inside each block follows the Transformer attention formulation~\cite{Vaswani2017Attention,Zerveas2021TST,Nie2023PatchTST}. 
Concretely, given a hidden sequence $h\in\mathbb{R}^{\Twin\times H}$, we form:
\begin{equation}
  (Q,K,V) = (hW_Q,\; hW_K,\; hW_V).
  \label{eq:qkv}
\end{equation}
The scaled dot-product attention is then
\begin{equation}
  \mathrm{Attn}(h)
  =
  \mathrm{softmax}\!\left(
    \frac{QK^\top}{\sqrt{d_k}}
  \right)V .
  \label{eq:scaled-attn}
\end{equation}
The attention is applied along the temporal dimension, so each time
step can attend to other time steps within the same window. We use a pre-normalized residual block:
\begin{align}
  h'
  &=
  h
  +
  \mathrm{MHA}\!\left(\mathrm{LN}(h)\right),
  \notag\\
  \mathrm{Block}_{\mathrm{enc}}(h)
  &=
  h'
  +
  \mathrm{FFN}\!\left(\mathrm{LN}(h')\right),
  \label{eq:encoder-block}
\end{align}
where $\mathrm{MHA}$ denotes multi-head self-attention built from \autoref{eq:scaled-attn}, 
and $\mathrm{FFN}$ is a position-wise feed-forward network. 
The full encoder is a stack of such blocks:
\begin{equation}
  h_{\mathrm{enc}}
  =
  \mathcal{E}_\theta(h^{(0)})
  =
  \mathrm{Block}_{\mathrm{enc}}^{(n_{\mathrm{enc}})}
  \circ \cdots \circ
  \mathrm{Block}_{\mathrm{enc}}^{(1)}(h^{(0)}).
  \label{eq:encoder-stack}
\end{equation}

The bottleneck representation is obtained by a dedicated bottleneck layer normalization:
\begin{equation}
  z
  =
  \mathrm{LN}_{\mathrm{bot}}(h_{\mathrm{enc}}).
  \label{eq:bottleneck}
\end{equation}
Here $\mathrm{LN}_{\mathrm{bot}}$ is applied independently at each time step over the hidden dimension. 
For a hidden vector $h_{\mathrm{enc},t,:}$, it is
\begin{equation}
  z_{t,h}
  =
  \gamma_h
  \frac{
    h_{\mathrm{enc},t,h}
    - \mu_t
  }{
    \sqrt{\sigma_t^2+\epsilon}
  }
  + \beta_h,
  \label{eq:bottleneck-ln}
\end{equation}
where $\mu_t$ and $\sigma_t^2$ are the mean and variance of $h_{\mathrm{enc},t,:}$ across hidden channels. 
Thus $z\in\mathbb{R}^{\Twin\times H}$ preserves the temporal resolution of the input while exposing a normalized hidden representation to
the decorrelation loss $\Ldecor$ and the cross-correlation-map loss $\Lcorr$, which will be discussed in later section.

The decoder maps the bottleneck representation back to a hidden sequence with the same temporal resolution. 
We use a stack of decoder sequence blocks with the same pre-normalized self-attention and feed-forward structure:
\begin{equation}
  h_{\mathrm{dec}}
  =
  \mathcal{D}_\theta(z)
  =
  \mathrm{Block}_{\mathrm{dec}}^{(n_{\mathrm{dec}})}
  \circ \cdots \circ
  \mathrm{Block}_{\mathrm{dec}}^{(1)}(z).
  \label{eq:decoder-stack}
\end{equation}
The velocity head then projects the decoded hidden sequence back to the velocity field in time-series channel space:
\begin{equation}
  v_\theta(X_t,t,\Mcond,\Xcond,\Xprior)
  =
  W_{\mathrm{out}} h_{\mathrm{dec}} .
  \label{eq:velocity-head}
\end{equation}

The prior projection $W_{\mathrm{prior}}$ is initialized with zero
weights and no bias. Therefore, the prior stream is inert at
initialization and also inactive under unconditional sampling, where
$(\Mcond,\Xcond,\Xprior)=(0,0,0)$. This design keeps the inference
interface identical to a standard unconditional linear-path velocity
predictor while still allowing masked conditioning during training.

\subsection{Imputation-Guided Dual-Pass Training}
\label{sec:method:idg}

Given the shared predictor above, training should expose the same
velocity field to both complete-window generation and conditional
hidden-cell recovery.  We do this with two linear-path flow-matching
views of each complete window: each view draws a noise endpoint,
forms $X_t=(1-t)X_0+tX_1$, and supervises the constant target velocity
$X_1-X_0$ on the cells where that view is responsible.  The generation
branch supervises all observed cells, while the masked auxiliary branch
uses the same velocity target only on hidden cells.

For each complete window $X_0$, the generation branch samples time
$t^g\sim U[0,1]$ and noise $X_1^g\sim\mathcal{N}(0,I)$, forms
$X_t^g=(1-t^g)X_0+t^gX_1^g$, and predicts
\begin{align}
  V^{\mathrm{gen}}
    &=v_\theta(X_t^g,t^g,0,0,0),
    \label{eq:vgen}\\
  \Lgen
    &=\big\langle\|V^{\mathrm{gen}}-(X_1^g-X_0)\|_2^2\big\rangle_{\Mobs},
    \label{eq:lgen}
\end{align}
where $\langle f\rangle_M$ denotes the
mask-restricted average over active cells as mentioned in \autoref{eq:masked-average}.
On fully observed generation benchmarks, $\Mobs=\mathbf{1}$.

The same forward pass also gives a clean-sample estimate through the linear-path identity:
\begin{equation}
  \hat{X}_0^{\mathrm{gen}} = X_t^g-t^gV^{\mathrm{gen}}.
  \label{eq:x0g}
\end{equation}
As illustrated in \autoref{eq:fm-inversion}, this estimate is not used as a hard replacement.
It is detached and used only as a soft prior for the auxiliary masked view.
Under the linear-path objective, $X_t-tV$ is the one-step clean-window estimate implied by the predicted velocity; 
passing it to the masked branch therefore gives the auxiliary task a generation-consistent prior without changing the unconditional sampler.

Independently, the masked auxiliary imputation branch draws
$t^i\sim U[0,1]$, $X_1^i\sim\mathcal{N}(0,I)$, and
$X_t^i=(1-t^i)X_0+t^iX_1^i$.  A random partition
$(\Mcond,\Mtgt)$ hides target cells and leaves the remaining cells as
context:
\begin{align}
  \Xcond &= \Mcond\odot X_0, \label{eq:xcond}\\
  \Xprior &= (1-\Mcond)\odot
    \mathrm{sg}[\hat{X}_0^{\mathrm{gen}}], \label{eq:xprior}
\end{align}
where $\odot$ denotes element-wise multiplication. The auxiliary prediction and loss are
\begin{align}
  V^{\mathrm{imp}}
    &=v_\theta(X_t^i,t^i,\Mcond,\Xcond,\Xprior),
    \label{eq:vimp}\\
  \Limp
    &=\big\langle\|V^{\mathrm{imp}}-(X_1^i-X_0)\|_2^2\big\rangle_{\Mtgt}.
    \label{eq:limp}
\end{align}
The stop-gradient $\mathrm{sg}[*]$ in \eqref{eq:xprior} is essential, 
since the auxiliary loss can train how the shared predictor uses the prior, 
but it cannot back-propagate through the generation pass that produced the prior.
Across masks, this branch asks the model to recover many conditional views of the same complete sequence, 
giving the generation model additional supervision on temporal and cross-channel dependencies.

\begin{figure*}[t]
  \centering
    \includegraphics[width=1\textwidth]{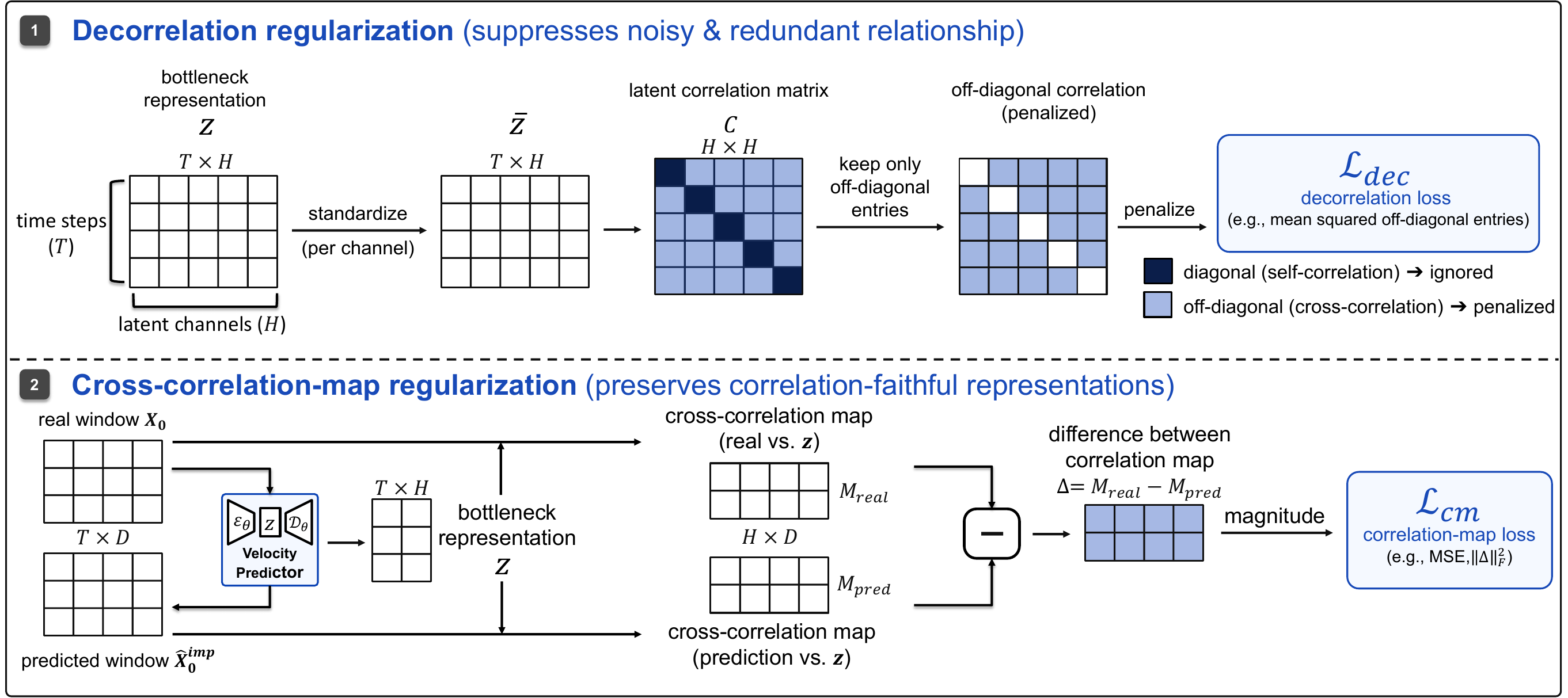}
  \caption{Correlation-aware bottleneck regularization. The
  decorrelation loss $\mathcal{L}_{\mathrm{dec}}$ suppresses redundant
  bottleneck dimensions by penalizing off-diagonal latent correlations.
  The cross-correlation-map loss $\mathcal{L}_{\mathrm{cm}}$ matches
  the $H\times D$ input--latent correlation maps computed from the real
  and reconstructed clean windows. The two losses encourage
  channel-decomposed and correlation-faithful representations using
  the already-computed masked-branch bottleneck, without adding another
  velocity-network forward pass.}
  \label{fig:cib_regularizer}
\end{figure*}

\subsection{Objective and Correlation-Aware Bottleneck}
\label{sec:method:lambda}
The dual-pass construction provides useful masked supervision, but it
also changes the relative amount of supervised signal contributed by
the two branches. In addition, without an explicit representation
bias, the bottleneck may encode redundant or noise-sensitive channel
patterns. We therefore combine the generation and auxiliary objectives
with lightweight correlation-aware bottleneck regularization.

The training objective is
\begin{equation}
  \mathcal{L}_{\mathrm{total}}
  =
  \lambda \mathcal{L}_{\mathrm{gen}}
  +
  \mathcal{L}_{\mathrm{imp}}
  +
  \mathcal{L}_{\mathrm{dec}} 
  +
  \mathcal{L}_{\mathrm{cm}}. 
  \label{eq:ltot}
\end{equation}
Here $\mathcal{L}_{\mathrm{gen}}$ is the generation loss,
$\mathcal{L}_{\mathrm{imp}}$ is the masked auxiliary imputation loss,
$\mathcal{L}_{\mathrm{dec}}$ is the bottleneck decorrelation loss, and
$\mathcal{L}_{\mathrm{cm}}$ is the cross-correlation-map loss.
The coefficient $\lambda$ balances full-window generation supervision
against masked auxiliary supervision. In practice, we use an empirical
piecewise-constant schedule that increases $\lambda$ later in training.
This gives the model stronger masked conditional supervision during the
early phase and then places more weight on the unconditional generation
objective as the sampler-facing velocity field becomes more stable. The
training process is summarized in \autoref{alg:train}.

The two bottleneck regularizers are computed from each masked-branch
window independently and then averaged over the minibatch. 
The first regularizer, $\mathcal{L}_{\mathrm{dec}}$, suppresses redundancy within the bottleneck channels, 
following the general redundancy-reduction principle used in decorrelation-based representation learning~\cite{Zbontar2021BarlowTwins,Bardes2022VICReg}. 
For one window, let $z\in\mathbb{R}^{\Twin\times H}$ denote the auxiliary-pass bottleneck representation. 
We temporally standardize each bottleneck channel:
\begin{equation}
  \bar{z}_{t,h}
  =
  \frac{
    z_{t,h}-\mu^z_h
  }{
    \sigma^z_h+\epsilon
  },
  \qquad
  \mu^z_h
  =
  \frac{1}{\Twin}\sum_t z_{t,h}.
  \label{eq:z-standardize}
\end{equation}
The within-window bottleneck correlation matrix is the empirical
temporal correlation between standardized bottleneck channels:
\begin{equation}
  C_{h,h'}
  =
  \frac{1}{\Twin}
  \sum_t
  \bar{z}_{t,h}\bar{z}_{t,h'} .
  \label{eq:bottleneck-corr}
\end{equation}
We penalize redundant latent channels by suppressing off-diagonal correlations in $C\in\mathbb{R}^{H\times H}$:
\begin{equation}
  \mathcal{L}_{\mathrm{dec}}
  =
  \frac{1}{H^2}
  \sum_{h\ne h'}
  \big(C_{h,h'}\big)^2 ,
  \label{eq:decor}
\end{equation}
with the final loss averaged over the minibatch.

The second regularizer $\mathcal{L}_{\mathrm{cm}}$ preserves the
input--latent dependency structure induced by the bottleneck. Let
\begin{equation}
  \hat{X}_0^{\mathrm{imp}}
  =
  X_t^i - t^i V^{\mathrm{imp}}
  \label{eq:x0-imp-estimate}
\end{equation}
denote the clean-window estimate from the masked auxiliary branch. We
compare how the real clean window and the reconstructed clean window
correlate with the bottleneck:
\begin{align}
  M^{\mathrm{real}}_{d,h}
  &=
  \frac{1}{\Twin}
  \sum_t
  \zeta(X_0)_{t,d}\zeta(z)_{t,h},
  \notag\\
  M^{\mathrm{rec}}_{d,h}
  &=
  \frac{1}{\Twin}
  \sum_t
  \zeta(\hat{X}_0^{\mathrm{imp}})_{t,d}\zeta(z)_{t,h},
  \notag\\
  \mathcal{L}_{\mathrm{cm}}
  &=
  \mathrm{MSE}\!\left(
    M^{\mathrm{rec}},
    M^{\mathrm{real}}
  \right),
  \label{eq:corrmap}
\end{align}
where $M^{\mathrm{real}},M^{\mathrm{rec}}\in\mathbb{R}^{D\times H}$.
Here $\zeta(\cdot)$ denotes per-window temporal standardization along
the time axis. For a window tensor $U\in\mathbb{R}^{\Twin\times D}$,
\begin{equation}
  \zeta(U)_{t,d}
  =
  \frac{
    U_{t,d}-\mu^U_d
  }{
    \sigma^U_d+\epsilon
  },
  \qquad
  \mu^U_d
  =
  \frac{1}{\Twin}\sum_t U_{t,d}.
  \label{eq:zeta}
\end{equation}

\subsection{Sampling Interface}
\label{sec:method:algo}

\begin{algorithm}[t]
\caption{One training step of \igfm{}.}
\label{alg:train}
  \footnotesize
  \linespread{1.2}\selectfont
  \DontPrintSemicolon
  \SetAlgoNlRelativeSize{-0}
  \SetNlSkip{0.8em}
  \SetKwInOut{Input}{input}
  \SetKwInOut{Output}{output}
  \Input{Batch $X_0$, mask sampler, generation weight $\lambda$.}
  \Output{updated velocity predictor $v_\theta$.}

  \nl \text{{\color{blue}// Draw masks and flow endpoints}}\;
  \nl Sample masks $(\Mcond,\Mtgt)$;\;
  \nl Sample generation pair $(t^g,X_1^g)$;\;
  \nl Sample auxiliary pair $(t^i,X_1^i)$;\;

  \nl \text{{\color{blue}// Generation branch}}\;
  \nl $X_t^g\gets(1-t^g)X_0+t^gX_1^g$;\;
  \nl $V^{\mathrm{gen}}\gets v_\theta(X_t^g,t^g,0,0,0)$;\;
  \nl $R^g\gets V^{\mathrm{gen}}-(X_1^g-X_0)$;\;
  \nl $\Lgen\gets \langle\|R^g\|_2^2\rangle_{\Mobs}$;\;
  \nl $\hat{X}_0^{\mathrm{gen}}\gets X_t^g-t^gV^{\mathrm{gen}}$;\;

  \nl \text{{\color{blue}// Masked auxiliary branch}}\;
  \nl $X_t^i\gets(1-t^i)X_0+t^iX_1^i$;\;
  \nl $\Xcond\gets\Mcond\odot X_0$;\;
  \nl $\bar{X}_0^g\gets\mathrm{sg}[\hat{X}_0^{\mathrm{gen}}]$;\;
  \nl $\Xprior\gets(1-\Mcond)\odot\bar{X}_0^g$;\;
  \nl $V^{\mathrm{imp}},z\gets v_\theta(X_t^i,t^i,\Mcond,\Xcond,\Xprior)$;\;
  \nl $R^i\gets V^{\mathrm{imp}}-(X_1^i-X_0)$;\;
  \nl $\Limp\gets \langle\|R^i\|_2^2\rangle_{\Mtgt}$;\;

  \nl \text{{\color{blue}// Correlation-aware bottleneck update}}\;
  \nl Compute $\Ldecor(z)$ and $\Lcorr(z,\hat{X}_0^{\mathrm{imp}},X_0)$;\;
  \nl $\Ltot\gets\lambda\Lgen+\Limp+\Ldecor+\Lcorr$;\;
  \nl Update $\theta$ with $\nabla_\theta\Ltot$;\;
  \nl \Return{$v_\theta$}
\end{algorithm}

Unconditional generation follows \autoref{alg:gen}: it starts from
Gaussian noise and integrates the probability-flow ODE with zero
conditioning streams:
\begin{equation}
  X_{t-\Delta t}=X_t-\Delta t\,
  v_\theta(X_t,t,0,0,0).
  \label{eq:gen-sampler}
\end{equation}
Because the prior and context streams are zeroed, this is the same
sampler used by a standard unconditional flow-matching model.
The same predictor can also be called with observed cells as context
for optional masked conditional sampling.  At each step, a generation-mode
forward produces $\hat{x}_0=X_t-t\,v_\theta(X_t,t,0,0,0)$; the
masked-conditioning forward then uses
$\Xcond=\Mobs\odot X^{\mathrm{obs}}$ and
$\Xprior=(1-\Mobs)\odot\hat{x}_0$ to update the hidden cells.
The final projection is calculated as: $X_0 = \Mobs\odot X^{\mathrm{obs}}+(1-\Mobs)\odot X_0$.
It guaranties exact preservation of the provided context.  
This interface, summarized in \autoref{alg:imp}, is included to clarify
how the trained predictor can be extended to masked conditional tasks.

\begin{algorithm}[t]
\caption{Unconditional sampling.}
\label{alg:gen}
  \footnotesize
  \linespread{1.2}\selectfont
  \DontPrintSemicolon
  \SetAlgoNlRelativeSize{-1}
  \SetNlSkip{0.8em}
  \SetKwInOut{Input}{input}
  \SetKwInOut{Output}{output}
  \Input{Velocity predictor $v_\theta$, step count $N$.}
  \Output{synthetic window $\hat{X}_0$.}

  \nl \text{{\color{blue}// Initialize from the prior}}\;
  \nl $X_t\sim\mathcal{N}(0,I)$;\;
  \nl $t\gets1$, $\Delta t\gets1/N$;\;
  \nl \text{{\color{blue}// Euler integration with zero conditioning}}\;
  \nl \For{$k\gets1$ to $N$}{
  \nl     $V\gets v_\theta(X_t,t,0,0,0)$;\;
  \nl     $X_t\gets X_t-\Delta t\,V$;\;
  \nl     $t\gets t-\Delta t$;\;}
  \nl \Return{$\hat{X}_0\gets X_t$}
\end{algorithm}

\begin{algorithm}[t]
\caption{Masked conditional sampling.}
\label{alg:imp}
  \footnotesize
  \linespread{1.2}\selectfont
  \DontPrintSemicolon
  \SetAlgoNlRelativeSize{-1}
  \SetNlSkip{0.8em}
  \SetKwInOut{Input}{input}
  \SetKwInOut{Output}{output}
  \Input{Observation $X^{\mathrm{obs}}$, mask $\Mobs$, predictor $v_\theta$, steps $N$.}
  \Output{conditional sample $\hat{X}_0$.}

  \nl \text{{\color{blue}// Initialize context and latent state}}\;
  \nl $\Xcond\gets\Mobs\odot X^{\mathrm{obs}}$;\;
  \nl $X_t\sim\mathcal{N}(0,I)$;\;
  \nl $t\gets1$, $\Delta t\gets1/N$;\;
  \nl \text{{\color{blue}// Alternate prior refresh and masked update}}\;
  \nl \For{$k\gets1$ to $N$}{
  \nl     $V^g\gets v_\theta(X_t,t,0,0,0)$;\;
  \nl     $\hat{x}_0\gets X_t-tV^g$;\;
  \nl     $\Xprior\gets(1-\Mobs)\odot\hat{x}_0$;\;
  \nl     $V^i\gets v_\theta(X_t,t,\Mobs,\Xcond,\Xprior)$;\;
  \nl     $X_t\gets X_t-\Delta t\,V^i$;\;
  \nl     $t\gets t-\Delta t$;\;}
  \nl \text{{\color{blue}// Enforce exact context preservation}}\;
  \nl $\hat{X}_0\gets\Mobs\odot X^{\mathrm{obs}}$;\;
  \nl $\hat{X}_0\gets\hat{X}_0+(1-\Mobs)\odot X_t$;\;
  \nl \Return{$\hat{X}_0$}
\end{algorithm}


\section{Experiments}
\label{sec:experiments}

We perform empirical evaluation to answer the following research questions:
\begin{itemize}
  \item \textbf{RQ1:} Does \igfm{} improve unconditional multivariate
  time-series generation quality over representative recent baselines
  under the standard short-window setting?
  \item \textbf{RQ2:} Can \igfm{} preserve temporal dynamics and
  cross-channel dependencies when the generation horizon becomes longer?
  \item \textbf{RQ3:} How much does each component of the imputation-guided
  dual-pass training recipe contribute to the final generation performance?
  \item \textbf{RQ4:} Beyond aggregate scalar metrics, does \igfm{} better
  align feature-level, population-level, and latent distributional structure
  with real time-series data?
\end{itemize}

\subsection{Experimental Settings}
\label{subsec:experiment-settings}

We follow the complete-data generation protocol established by recent
time-series generation work~\cite{Yuan2024DiffusionTS,Yang2024DiMTS}. All
models receive complete training windows. Unless otherwise stated, the window length $T$ is $64$, and synthetic samples are
generated with 200 Euler steps from $X_1\sim\mathcal{N}(0,I)$.

\noindent\textbf{Datasets.}\label{subsec:datasets}
\autoref{tab:datasets} lists the statistics of the datasets in our experiments. 
We utilize four public datasets spanning diverse domains, including finance, electricity, energy, and environment. 
These datasets are publicly available online~\cite{Godahewa2021Monash,Candanedo2017Appliances,Zhou2021Informer}.

\begin{table}[t]
\centering
\caption{Benchmark datasets.}
\label{tab:datasets}
\setlength{\tabcolsep}{5pt}
\scriptsize
\begin{tabular}{@{}lcccp{0.42\linewidth}@{}}
\toprule
Dataset & Sample & Channel & Frequency & Content \\
\midrule
Stocks   & 3685 & 6 & 1 day & Google stock prices and volume. \\
ETTh     & 17420 & 7 & 1 hour & Electricity load and oil temperature. \\
Energy   & 19735 & 28 & 10 min & Appliance energy and conditions. \\
KDD-Cup  & 10920 & 59 & 1 hour & London air-quality measurements. \\
\bottomrule
\end{tabular}
\end{table}
\begin{table*}[t]
\centering
\caption{Generation results with length 64. C-FID,
Corr., Disc., and Pred. denote Context-FID, Correlational,
Discriminative, and Predictive, respectively. All metrics are
lower-is-better. The best scores and the second best are in \textbf{bold} and
\underline{underlined}.}
\label{tab:main}
\setlength{\tabcolsep}{3pt}
\scriptsize
\resizebox{\textwidth}{!}{%
\begin{tabular}{ccccccccc}
\toprule
Metric & Dataset & IG-FM (Ours) & DiM-TS & PaD-TS & FourierDiff & Diffusion-TS & DiffWave & TimeVAE \\
\midrule
\multirow{4}{*}{\rotatebox[origin=c]{270}{C-FID}} 
 & Stocks  & \textbf{0.0111}$\pm$0.0109 & \underline{0.0419}$\pm$0.0133 & 0.0884$\pm$0.5099 & 0.4967$\pm$0.2857 & 0.5502$\pm$0.1034 & 3.3776$\pm$1.1240 & 0.3487$\pm$0.0193 \\
 & ETTh    & \textbf{0.0112}$\pm$0.0034 & \underline{0.0262}$\pm$0.0040 & 1.3183$\pm$0.0971 & 0.0321$\pm$0.0003 & 0.3191$\pm$0.0099 & 1.3731$\pm$0.0376 & 0.9113$\pm$0.0247 \\
 & Energy  & \textbf{0.0221}$\pm$0.0022 & \underline{0.0315}$\pm$0.0035 & 0.0643$\pm$0.0070 & 0.1960$\pm$0.0073 & 0.1318$\pm$0.0071 & 4.8899$\pm$0.5101 & 3.1035$\pm$0.0636 \\
 & KDD-Cup & \textbf{0.0207}$\pm$0.0012 & \underline{0.0262}$\pm$0.0017 & 0.1267$\pm$0.0184 & 0.2406$\pm$0.0099 & 0.7598$\pm$0.0555 & 3.6910$\pm$0.8172 & 1.7430$\pm$0.0984 \\
\midrule
\multirow{4}{*}{\rotatebox[origin=c]{270}{Corr.}} 
 & Stocks  & \textbf{0.0048}$\pm$0.0011 & \underline{0.0061}$\pm$0.0033 & 0.0082$\pm$0.0014 & 0.0244$\pm$0.0085 & 0.0064$\pm$0.0010 & 0.0194$\pm$0.0039 & 0.0944$\pm$0.0052 \\
 & ETTh    & \underline{0.0223}$\pm$0.0022 & 0.0275$\pm$0.0017 & 0.1233$\pm$0.0117 & \textbf{0.0186}$\pm$0.0008 & 0.0555$\pm$0.0022 & 0.2553$\pm$0.0266 & 0.0660$\pm$0.0121 \\
 & Energy  & \textbf{0.2955}$\pm$0.0346 & \underline{0.3657}$\pm$0.0313 & 1.1906$\pm$0.0798 & 0.9519$\pm$0.0173 & 0.6157$\pm$0.0903 & 7.1113$\pm$0.2673 & 1.9497$\pm$0.0706 \\
 & KDD-Cup & \textbf{1.5796}$\pm$0.2061 & \underline{3.0807}$\pm$0.3045 & 6.0532$\pm$0.1449 & 8.4280$\pm$0.2532 & 8.6494$\pm$0.1623 & 30.6564$\pm$2.8533 & 24.5815$\pm$1.3278 \\
\midrule
\multirow{4}{*}{\rotatebox[origin=c]{270}{Disc.}} 
 & Stocks  & \textbf{0.0110}$\pm$0.0141 & \underline{0.0292}$\pm$0.0258 & 0.0587$\pm$0.0623 & 0.0405$\pm$0.0116 & 0.1884$\pm$0.0191 & 0.1929$\pm$0.0233 & 0.1286$\pm$0.0251 \\
 & ETTh    & \textbf{0.0043}$\pm$0.0012 & 0.0147$\pm$0.0122 & 0.2155$\pm$0.0258 & \underline{0.0114}$\pm$0.0016 & 0.1005$\pm$0.0049 & 0.2028$\pm$0.0109 & 0.2039$\pm$0.0679 \\
 & Energy  & \underline{0.2055}$\pm$0.0035 & 0.2116$\pm$0.0176 & 0.3014$\pm$0.0109 & \textbf{0.1605}$\pm$0.0015 & 0.3136$\pm$0.0098 & 0.4319$\pm$0.0100 & 0.4999$\pm$0.0001 \\
 & KDD-Cup & \textbf{0.0263}$\pm$0.0185 & \underline{0.0937}$\pm$0.1239 & 0.4200$\pm$0.0059 & 0.3681$\pm$0.0010 & 0.2281$\pm$0.0117 & 0.4860$\pm$0.0073 & 0.4605$\pm$0.0053 \\
\midrule
\multirow{4}{*}{\rotatebox[origin=c]{270}{Pred.}} 
 & Stocks  & \textbf{0.0363}$\pm$0.0001 & 0.0368$\pm$0.0002 & 0.0393$\pm$0.0010 & \underline{0.0364}$\pm$0.0011 & 0.0402$\pm$0.0005 & 0.0376$\pm$0.0007 & 0.0387$\pm$0.0007 \\
 & ETTh    & \textbf{0.1127}$\pm$0.0011 & 0.1134$\pm$0.0020 & 0.1204$\pm$0.0006 & \underline{0.1129}$\pm$0.0024 & 0.1182$\pm$0.0020 & 0.1258$\pm$0.0007 & 0.1180$\pm$0.0026 \\
 & Energy  & \textbf{0.2462}$\pm$0.0005 & \underline{0.2477}$\pm$0.0004 & 0.2591$\pm$0.0015 & 0.2511$\pm$0.0003 & 0.2500$\pm$0.0001 & 0.2547$\pm$0.0003 & 0.2945$\pm$0.0028 \\
 & KDD-Cup & \textbf{0.0240}$\pm$0.0002 & \underline{0.0247}$\pm$0.0001 & 0.0268$\pm$0.0002 & 0.0269$\pm$0.0001 & 0.0330$\pm$0.0008 & 0.0301$\pm$0.0009 & 0.0295$\pm$0.0002 \\
\bottomrule
\end{tabular}%
}
\end{table*}

\noindent\textbf{Baselines.}\label{subsec:baselines}
We compare \igfm{} with representative time-series generation models that
cover VAE-based, diffusion-based, and state-space-based generative
frameworks. We reuse the released checkpoints and sampling protocol of each
baseline when available, window all samples to the same length as the real
reference set, and recompute all metrics under one unified evaluation
pipeline.
\begin{itemize}
  \item \textbf{DiffWave (2021)}~\cite{Kong2021DiffWave} is a diffusion generator originally proposed for waveform synthesis and adapted as a time-series diffusion baseline.
  \item \textbf{TimeVAE (2022)}~\cite{Desai2021TimeVAE} is a variational autoencoder designed for multivariate time-series generation.
  \item \textbf{Diffusion-TS (2024)}~\cite{Yuan2024DiffusionTS} generates time series with a diffusion model enhanced by temporal representation and Fourier-domain objectives.
  \item \textbf{FourierDiff (2024)}~\cite{Crabbe2024FourierDiff} performs diffusion-based time-series generation in the frequency domain.
  \item \textbf{PaD-TS (2025)}~\cite{Li2025PaDTS} introduces population-aware diffusion to improve distributional fidelity of generated time series.
  \item \textbf{DiM-TS (2026)}~\cite{Yang2024DiMTS} uses Mamba-based lag-fusion and channel-permutation modules for multivariate time-series generation.
\end{itemize}

\noindent\textbf{Metrics.}\label{sec:evaluation_metrics}
We evaluate the performance from three aspects: distributional fidelity,
temporal and cross-channel dependency preservation, and downstream utility.
The four headline metrics follow prior time-series generation
work~\cite{Yoon2019TimeGAN,Yuan2024DiffusionTS,Li2025PaDTS}; 
the feature and population-level metrics follow TSGBench~\cite{Ang2024TSGBench} and PaD-TS~\cite{Li2025PaDTS}.
All reported metrics are lower-is-better.

\noindent\emph{Distributional fidelity.}
\begin{itemize}
  \item \textbf{Context-FID score.} This metric replaces the original FID
  feature space with a time-series representation learned by a pretrained
  TS2Vec model~\cite{Yue2022TS2Vec,Yuan2024DiffusionTS}. Real and synthetic
  windows are first encoded by TS2Vec, and the Fr\'echet distance is then
  computed between the two representation distributions. A lower score
  indicates that the synthetic distribution is closer to the real data,
  which is generally more beneficial for downstream forecasting.

  \item \textbf{Discriminative score.} A two-layer GRU classifier is trained
  to distinguish synthetic windows from real windows, where synthetic
  samples are labeled as $0$ and real samples as $1$. Given $S$ real samples
  $\{x_n^r\}_{n=1}^{S}$ and $S$ synthetic samples $\{x_n^f\}_{n=1}^{S}$, the
  score is the absolute distance between the classifier accuracy and random
  guessing. A score of $0$ means the two distributions are indistinguishable
  and $0.5$ means trivial separability.

  \item \textbf{Marginal Distribution Difference (MDD).} For each dimension
  and time step, histograms of generated values are constructed using the
  bin centers and widths from the real series. The average absolute
  bin-wise difference quantifies marginal distribution alignment.

  \item \textbf{Skewness Difference (SD).} Skewness measures distributional
  asymmetry. We compute skewness for real and generated time series and
  report their absolute difference.

  \item \textbf{Kurtosis Difference (KD).} Kurtosis measures tail behavior
  and the presence of extreme deviations from the mean. The kurtosis
  difference is the absolute difference between the real and generated
  kurtosis values.

  \item \textbf{Value Distribution Shift (VDS).} This metric measures
  population-level value-distribution shift by comparing the value
  distribution of each channel in real data with its counterpart in
  synthetic data and averaging the distribution distances across channels.
\end{itemize}

\noindent\emph{Temporal and cross-channel dependency preservation.}
\begin{itemize}
  \item \textbf{Correlational score.} This metric measures whether synthetic
  data preserves cross-channel dependency. We compute Pearson correlation
  matrices for real and synthetic data and report the average absolute
  element-wise difference between the two matrices.

  \item \textbf{Autocorrelation Difference (ACD).} This metric compares the
  autocorrelation of real and generated time series, measuring whether the
  synthetic data preserves temporal dependency patterns.

  \item \textbf{Functional Dependency Distribution Shift (FDDS).} This
  metric measures population-level dependency shift by comparing the
  distribution of functional dependency scores between every pair of
  channels in real and synthetic data. It captures whether the generated
  population preserves the cross-channel dependency structure of the real
  population.
\end{itemize}

\noindent\emph{Downstream utility.}
\begin{itemize}
  \item \textbf{Predictive score.} This metric uses the same GRU-based
  architecture as the discriminative score but evaluates downstream utility
  under the Train-Synthetic-Test-Real protocol. A predictor is trained on
  generated data and evaluated on real held-out windows using mean absolute
  prediction error.
\end{itemize}

\subsection{Main Generation Results}
\label{subsec:main-results}

To answer RQ1, we evaluate generation performance with time window size as 64, as shown in \autoref{tab:main}. 

\begin{table*}[t]
\centering
\caption{Long-term time-series generation results at $T{=}128$ and
$T{=}256$.
All metrics are lower-is-better. To save space, we omit DiffWave, 
the least competitive baseline in the main generation results. 
The best scores are in \textbf{bold} and the second best are \underline{underlined}. N.A. where models did not converge during training.}
\label{tab:long}
\setlength{\tabcolsep}{3pt}
\scriptsize
\resizebox{\textwidth}{!}{%
\begin{tabular}{ccccccccc}
\toprule
Metric & Length & Dataset & IG-FM (Ours) & DiM-TS & PaD-TS & FourierDiff & Diffusion-TS & TimeVAE \\
\midrule
\multirow{8}{*}{\rotatebox[origin=c]{270}{C-FID}}
 & \multirow{4}{*}{128} & Stocks  & \textbf{0.0125}$\pm$0.0029 & \underline{0.0757}$\pm$0.0069 & 1.2670$\pm$0.4906 & 1.4171$\pm$0.7916 & 0.6258$\pm$0.0505 & 0.5099$\pm$0.0545 \\
 &                      & ETTh    & \textbf{0.0228}$\pm$0.0007 & \underline{0.0758}$\pm$0.0071 & 3.3307$\pm$0.3042 & 0.0909$\pm$0.0114 & 1.1468$\pm$0.4840 & 1.0704$\pm$0.0853 \\
 &                      & Energy  & \textbf{0.0279}$\pm$0.0003 & \underline{0.0503}$\pm$0.0048 & 0.2314$\pm$0.0221 & 0.3049$\pm$0.0055 & 0.1281$\pm$0.0133 & 4.9616$\pm$0.0568 \\
 &                      & KDD-Cup & \textbf{0.0504}$\pm$0.0015 & \underline{0.0554}$\pm$0.0108 & 0.6618$\pm$0.0552 & 0.4597$\pm$0.0206 & 0.9509$\pm$0.0176 & 4.7677$\pm$0.3250 \\
\cmidrule(l){2-9}
 & \multirow{4}{*}{256} & Stocks  & \textbf{0.0228}$\pm$0.0016 & \underline{0.0496}$\pm$0.0193 & 1.4392$\pm$0.3416 & 65.8895$\pm$51.4320 & 0.7050$\pm$0.1288 & 0.4554$\pm$0.0403 \\
 &                      & ETTh    & \textbf{0.0953}$\pm$0.0007 & \underline{0.1276}$\pm$0.0047 & 3.5495$\pm$0.4307 & 0.1769$\pm$0.0028 & 2.2896$\pm$0.1282 & 1.2165$\pm$0.1305 \\
 &                      & Energy  & \textbf{0.0211}$\pm$0.0022 & \underline{0.0492}$\pm$0.0025 & 0.3889$\pm$0.0573 & 0.6262$\pm$0.0054 & 0.1527$\pm$0.0076 & 8.2126$\pm$0.2181 \\
 &                      & KDD-Cup & \textbf{0.0261}$\pm$0.0008 & \underline{0.0711}$\pm$0.0004 & 1.5343$\pm$0.1683 & N.A. & 0.9115$\pm$0.0328 & 10.3354$\pm$0.4932 \\
\midrule
\multirow{8}{*}{\rotatebox[origin=c]{270}{Corr.}}
 & \multirow{4}{*}{128} & Stocks  & \textbf{0.0032}$\pm$0.0004 & \underline{0.0036}$\pm$0.0016 & 0.0171$\pm$0.0104 & 0.0584$\pm$0.0068 & 0.0091$\pm$0.0050 & 0.0903$\pm$0.0077 \\
 &                      & ETTh    & \textbf{0.0187}$\pm$0.0005 & 0.0262$\pm$0.0019 & 0.1690$\pm$0.0223 & \underline{0.0236}$\pm$0.0028 & 0.0909$\pm$0.0135 & 0.0604$\pm$0.0057 \\
 &                      & Energy  & \textbf{0.3122}$\pm$0.0259 & \underline{0.4600}$\pm$0.0493 & 1.1730$\pm$0.0243 & 1.2029$\pm$0.0751 & 0.4646$\pm$0.0504 & 2.2677$\pm$0.0702 \\
 &                      & KDD-Cup & \textbf{1.8307}$\pm$0.3416 & \underline{2.9358}$\pm$0.8437 & 7.1981$\pm$0.3366 & 9.9427$\pm$0.2693 & 8.9940$\pm$0.3300 & 27.3692$\pm$0.5421 \\
\cmidrule(l){2-9}
 & \multirow{4}{*}{256} & Stocks  & \underline{0.0040}$\pm$0.0003 & \textbf{0.0037}$\pm$0.0017 & 0.0102$\pm$0.0021 & 0.0319$\pm$0.0218 & 0.0114$\pm$0.0045 & 0.0658$\pm$0.0013 \\
 &                      & ETTh    & \textbf{0.0143}$\pm$0.0010 & \underline{0.0282}$\pm$0.0002 & 0.1574$\pm$0.0219 & 0.0305$\pm$0.0027 & 0.1296$\pm$0.0050 & 0.0556$\pm$0.0142 \\
 &                      & Energy  & \textbf{0.1833}$\pm$0.0314 & \underline{0.3076}$\pm$0.0469 & 0.8885$\pm$0.1663 & 1.6418$\pm$0.0076 & 0.4706$\pm$0.0572 & 2.5432$\pm$0.0426 \\
 &                      & KDD-Cup & \textbf{1.9163}$\pm$0.2075 & \underline{3.0634}$\pm$0.3444 & 7.9613$\pm$0.1650 & 139.2076$\pm$0.0000 & 8.9947$\pm$0.3347 & 17.6538$\pm$1.5141 \\
\midrule
\multirow{8}{*}{\rotatebox[origin=c]{270}{Disc.}}
 & \multirow{4}{*}{128} & Stocks  & \textbf{0.0131}$\pm$0.0023 & 0.0879$\pm$0.0425 & 0.1698$\pm$0.0642 & \underline{0.0510}$\pm$0.0055 & 0.1961$\pm$0.0186 & 0.1067$\pm$0.0547 \\
 &                      & ETTh    & \textbf{0.0047}$\pm$0.0003 & 0.0296$\pm$0.0031 & 0.2621$\pm$0.0362 & \underline{0.0256}$\pm$0.0036 & 0.1614$\pm$0.0394 & 0.2178$\pm$0.0440 \\
 &                      & Energy  & \textbf{0.2601}$\pm$0.0027 & 0.4165$\pm$0.0205 & 0.3910$\pm$0.0176 & \underline{0.2618}$\pm$0.0071 & 0.3880$\pm$0.0152 & 0.4998$\pm$0.0001 \\
 &                      & KDD-Cup & \textbf{0.0933}$\pm$0.0025 & 0.3568$\pm$0.1193 & 0.4518$\pm$0.0231 & 0.4454$\pm$0.0052 & \underline{0.2781}$\pm$0.0433 & 0.4621$\pm$0.0107 \\
\cmidrule(l){2-9}
 & \multirow{4}{*}{256} & Stocks  & \textbf{0.0070}$\pm$0.0028 & \underline{0.0520}$\pm$0.0181 & 0.1881$\pm$0.0189 & 0.2110$\pm$0.0599 & 0.2094$\pm$0.0191 & 0.0670$\pm$0.0418 \\
 &                      & ETTh    & \textbf{0.0045}$\pm$0.0017 & \underline{0.0163}$\pm$0.0045 & 0.2527$\pm$0.0468 & 0.0296$\pm$0.0016 & 0.2304$\pm$0.0082 & 0.1892$\pm$0.0714 \\
 &                      & Energy  & \textbf{0.3586}$\pm$0.0062 & 0.4735$\pm$0.0020 & 0.3956$\pm$0.0377 & \underline{0.3714}$\pm$0.0162 & 0.3954$\pm$0.0517 & 0.4998$\pm$0.0001 \\
 &                      & KDD-Cup & \textbf{0.0148}$\pm$0.0071 & 0.3025$\pm$0.1262 & 0.4156$\pm$0.0537 & N.A. & \underline{0.2546}$\pm$0.0129 & 0.4803$\pm$0.0039 \\
\midrule
\multirow{8}{*}{\rotatebox[origin=c]{270}{Pred.}}
 & \multirow{4}{*}{128} & Stocks  & \textbf{0.0358}$\pm$0.0001 & 0.0361$\pm$0.0001 & 0.0379$\pm$0.0014 & \underline{0.0360}$\pm$0.0000 & 0.0389$\pm$0.0002 & 0.0374$\pm$0.0006 \\
 &                      & ETTh    & \textbf{0.1007}$\pm$0.0033 & 0.1101$\pm$0.0063 & 0.1206$\pm$0.0029 & \underline{0.1068}$\pm$0.0045 & 0.1178$\pm$0.0045 & 0.1155$\pm$0.0017 \\
 &                      & Energy  & \textbf{0.2446}$\pm$0.0006 & \underline{0.2458}$\pm$0.0008 & 0.2555$\pm$0.0008 & 0.2520$\pm$0.0005 & 0.2500$\pm$0.0008 & 0.3124$\pm$0.0009 \\
 &                      & KDD-Cup & \textbf{0.0233}$\pm$0.0002 & \underline{0.0237}$\pm$0.0003 & 0.0306$\pm$0.0003 & 0.0269$\pm$0.0002 & 0.0345$\pm$0.0006 & 0.0285$\pm$0.0002 \\
\cmidrule(l){2-9}
 & \multirow{4}{*}{256} & Stocks  & \textbf{0.0350}$\pm$0.0001 & \underline{0.0351}$\pm$0.0001 & 0.0382$\pm$0.0008 & 0.0363$\pm$0.0017 & 0.0371$\pm$0.0003 & 0.0357$\pm$0.0003 \\
 &                      & ETTh    & \textbf{0.0996}$\pm$0.0008 & 0.1120$\pm$0.0066 & 0.1239$\pm$0.0091 & \underline{0.0997}$\pm$0.0061 & 0.1232$\pm$0.0054 & 0.1090$\pm$0.0040 \\
 &                      & Energy  & \textbf{0.2439}$\pm$0.0007 & \underline{0.2451}$\pm$0.0007 & 0.2526$\pm$0.0000 & 0.2522$\pm$0.0002 & 0.2538$\pm$0.0047 & 0.3260$\pm$0.0037 \\
 &                      & KDD-Cup & \underline{0.0228}$\pm$0.0001 & \textbf{0.0227}$\pm$0.0001 & 0.0319$\pm$0.0003 & N.A. & 0.0293$\pm$0.0016 & 0.0273$\pm$0.0000 \\
\bottomrule
\end{tabular}%
}
\end{table*}

\noindent\textbf{Distributional fidelity and sample realism.}
\igfm{} achieves the best C-FID on all four datasets, reducing the score
over the best-performing baseline by $73.5\%$ on Stocks, $57.3\%$ on ETTh,
$29.8\%$ on Energy, and $21.0\%$ on KDD-Cup. This indicates that the
imputation-guided auxiliary view improves representation-level alignment
between real and generated time series, even on lower-channel datasets
where several baselines already capture local temporal patterns.

The Disc. score provides a complementary view of sample realism. \igfm{}
achieves the lowest Disc. on Stocks, ETTh, and KDD-Cup, with relative
reductions of $62.3\%$, $62.3\%$, and $71.9\%$ over the second-best
method, respectively. On Energy, FourierDiff obtains the lowest Disc.,
while \igfm{} ranks second and remains ahead of DiM-TS.
This pattern suggests that the advantage of \igfm{} is broadly consistent,
although not every discriminator-based comparison yields the same ordering
as C-FID.

\noindent\textbf{Dependency preservation and downstream utility.}
\igfm{} obtains the best Corr. score on Stocks, Energy, and KDD-Cup,
reducing the score by $21.3\%$, $19.2\%$, and $48.7\%$, respectively,
relative to the best-performing baseline in each case. On ETTh, \igfm{}
ranks second behind FourierDiff. These results indicate that the proposed training objective is
associated with better marginal sample fidelity and preservation of
cross-channel covariance structure.

The distinction is more pronounced on Energy and KDD-Cup, which contain
28 and 59 channels, respectively. On these two datasets, DiM-TS is the
strongest baseline on C-FID and Corr., yet \igfm{} still achieves better
scores on both metrics. This suggests that masked conditional views provide
useful dependency-related supervision during training, without requiring
a separate channel-specific module at inference time. For Pred., \igfm{}
achieves the lowest score on all four datasets, reducing the score over the
strongest baseline by $0.3\%$ on Stocks, $0.2\%$ on ETTh, $0.6\%$ on
Energy, and $2.8\%$ on KDD-Cup. Since Pred. values are tightly
clustered across methods, we interpret this metric mainly as evidence of
preserved downstream utility rather than as the primary source of method
separation.


\subsection{Long-Horizon Generation}
\label{subsec:long-sequence}

We further evaluate \igfm{} and the baselines under longer generation
windows $\Twin\in\{128,256\}$ on all four benchmarks to answer RQ2. This
setting evaluates whether a model can maintain temporal dynamics and
cross-channel dependencies as the generated horizon increases. Compared
with the $\Twin{=}64$ setting in \autoref{tab:main}, longer windows provide
more opportunities for temporal drift and dependency mismatch, making them
a useful stress test for multivariate generation.

\noindent\textbf{Long-horizon fidelity and dependency preservation.}
\autoref{tab:long} shows that \igfm{} achieves the lowest C-FID in all
eight dataset-length settings. Compared with the best-performing
non-\igfm{} baseline in each row, \igfm{} reduces C-FID by $50.8\%$ on
average. For Corr., \igfm{} obtains the best score in seven of eight
settings, with an average reduction of $32.7\%$ on those rows. The only
exception is Stocks at $\Twin{=}256$, where \igfm{} ranks second and remains
within $8.1\%$ of DiM-TS.

The C-FID advantage remains large at both horizons: the average reduction
over the best-performing baseline is $51.7\%$ at $\Twin{=}128$ and
$49.9\%$ at $\Twin{=}256$. These results indicate that the auxiliary
imputation view is not limited to short-window generation, and continues to
support representation-level fidelity as the horizon increases.

\noindent\textbf{Sample realism and forecasting utility.}
\igfm{} also obtains the lowest Disc. score in all eight settings, with an
average reduction of $60.0\%$ over the best-performing non-\igfm{}
baseline. A lower Disc. score indicates that synthetic and real samples are
less distinguishable by the evaluation classifier, supporting the sample
realism observed under longer horizons. Pred. is less separable across
methods: \igfm{} is best in seven of eight settings and remains within
$0.4\%$ of the best method on $\Twin{=}256$ KDD-Cup. Therefore, Pred.
mainly supports the conclusion that the generated data retain downstream
forecasting utility, while C-FID, Corr., and Disc. provide clearer
separation among the generators.

\subsection{Ablation Study}
\label{subsec:ablation}

To answer RQ3, we progressively add the proposed components to V1, which is a raw flow-matching baseline.
V2 adds the imputation branch with soft prior cross-talk, 
V3 adds $\Ldecor$, and V4 adds $\Lcorr$ to obtain the full \igfm{} model. 
All other settings are fixed.
\begin{figure}[!t]
  \centering
  \includegraphics[width=\linewidth]{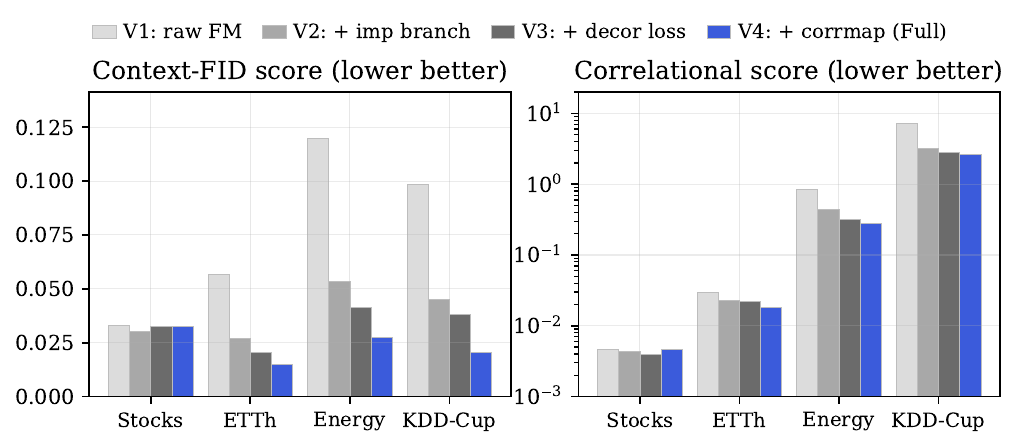}
  \vspace{-2ex}
  \caption{Ablation study on four datasets at $\Twin{=}64$. Each component
  is added progressively from V1 (raw flow matching) to V4 (full \igfm{}).
  All variants share the same backbone architecture and training protocol.
  Lower is better for both C-FID and Corr.; the Corr. axis is shown in log
  scale because KDD-Cup has a larger magnitude.}
  \vspace{-2ex}
  \label{fig:ablation}
\end{figure}

As shown in \autoref{fig:ablation}, the higher-dimensional datasets
benefit consistently as components are added. On ETTh, Energy, and KDD-Cup,
both C-FID and Corr. improve monotonically from V1 to V4. The largest
single jump generally comes from V1 to V2, where the imputation branch with
soft prior cross-talk reduces C-FID by $52.5\%$--$55.1\%$ and Corr. by
$23.5\%$--$55.0\%$. This indicates that the main benefit does not come
merely from adding regularization, but from exposing the shared velocity
predictor to conditional recovery views that remain coupled to generation.
Unlike a stand-alone imputation objective, the soft prior makes the
auxiliary branch condition on the generation branch's own clean-window
estimate. The auxiliary task therefore regularizes the same velocity field
used at sampling time, which is consistent with the simultaneous improvement
in representation fidelity (C-FID) and channel dependency preservation
(Corr.).

The two feature-decoupling losses provide further gains after the
imputation branch. Adding $\Ldecor$ reduces C-FID by $15.3\%$--$24.2\%$
on ETTh, Energy, and KDD-Cup, and also improves Corr. on all three
datasets. This suggests that discouraging redundant bottleneck dimensions
helps the model allocate capacity to distinct temporal and channel factors.
Adding $\Lcorr$ gives the final improvement, especially on C-FID, because
it directly matches the dependency map between the reconstructed clean
window and the bottleneck representation. Thus, V3 mainly sharpens the
latent representation, while V4 explicitly anchors that representation to
cross-channel statistics. As a result, V4 achieves the best score on every
metric cell for ETTh, Energy, and KDD-Cup, reducing C-FID by
$73.1\%$--$79.0\%$ and Corr. by $39.7\%$--$67.9\%$ relative to V1.

\begin{figure*}[!t]
  \centering
  \includegraphics[width=\linewidth]{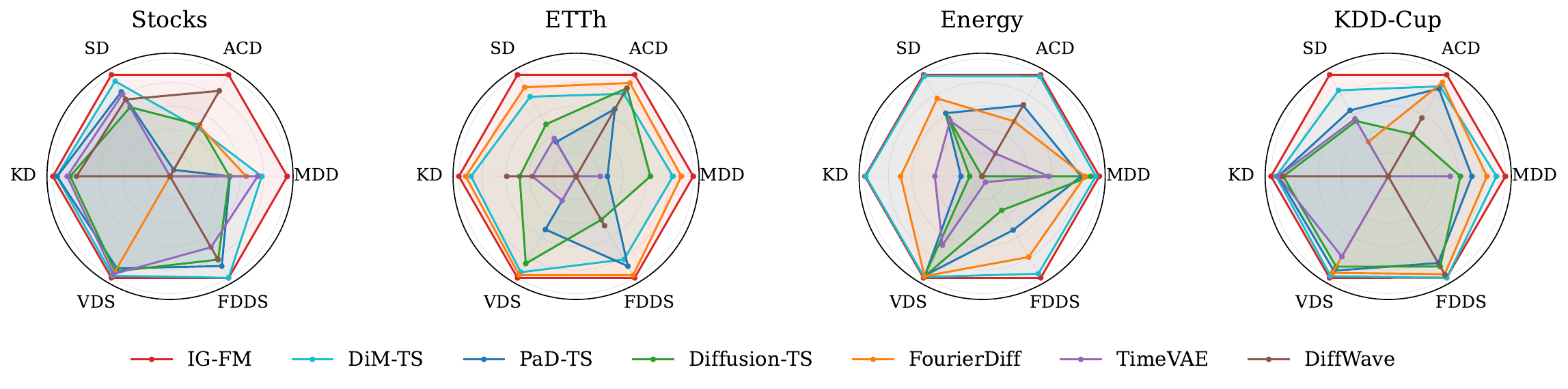}
  \vspace{-5ex}
  \caption{Feature- and population-level radar for the seven generators on
  the four benchmarks at $\Twin{=}64$. MDD, ACD, SD, and KD denote
  Marginal Distribution Difference, Autocorrelation Difference, Skewness
  Difference, and Kurtosis Difference; VDS and FDDS denote Value
  Distribution Shift and Functional Dependency Distribution Shift. Each
  polygon is one model. Axes are normalized and inverted, the outer
  hexagon marks the best per-axis score.}
  \label{fig:feature-pop}
\end{figure*}

\begin{figure*}[!t]
  \centering
  \includegraphics[width=\linewidth]{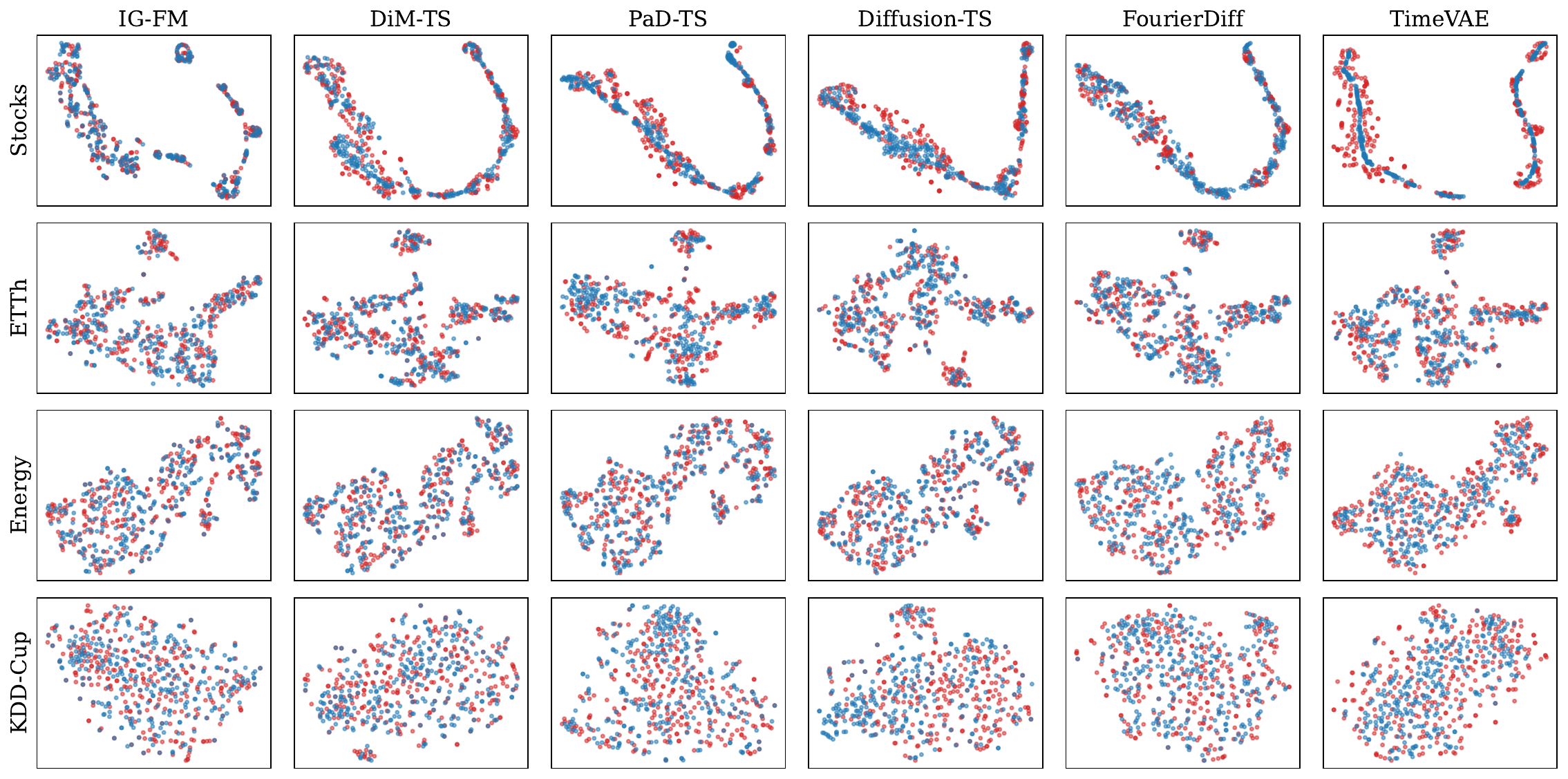}
  \vspace{-2ex}
  \caption{Full t-SNE grid across all (dataset, baseline) cells. Each
  window is flattened and embedded into $2$-D; each subplot overlays real
  (\textcolor{red}{red}) and synthetic (\textcolor{blue}{blue}) windows.}
  \vspace{-2ex}
  \label{fig:tsne_grid}
\end{figure*}

Stocks is the main exception. Because it has only six channels, the raw
flow-matching baseline is already competitive and the absolute margins are
small. V2 gives the lowest C-FID, reducing it from $0.0113$ to $0.0103$,
whereas V3 gives the lowest Corr., reducing it from $0.0047$ to $0.0039$.
The full V4 model preserves the strong C-FID of V3 at $0.0111$, but its
Corr. rises to $0.0048$. This suggests that when the number of channel pairs
is small, explicit feature disentanglement can slightly compete with the
representation-level alignment learned from the imputation view. Overall,
the ablation indicates that imputation-guided training is the dominant
source of improvement across datasets, while the feature-decoupling losses
are most useful when the data contain richer cross-channel structure.

\subsection{Feature- and Population-Level Statistical Analysis}
\label{subsec:feature-population}

The headline metrics report a single scalar per (dataset, model), so they
do not reveal which statistical properties are being preserved or lost.
We therefore complement the main comparison with six fine-grained
statistics in \autoref{fig:feature-pop}. The first four axes are
feature-level statistics computed per (channel, time step) and then
averaged; the remaining two are population-level statistics that compare
dataset-wide value distributions and channel-pair dependency
distributions. Following convention, each axis is
min--max normalized across models and inverted, so larger values are better
and the outer hexagon denotes the best score on each axis.

\begin{figure*}[!t]
  \centering
  \includegraphics[width=\linewidth]{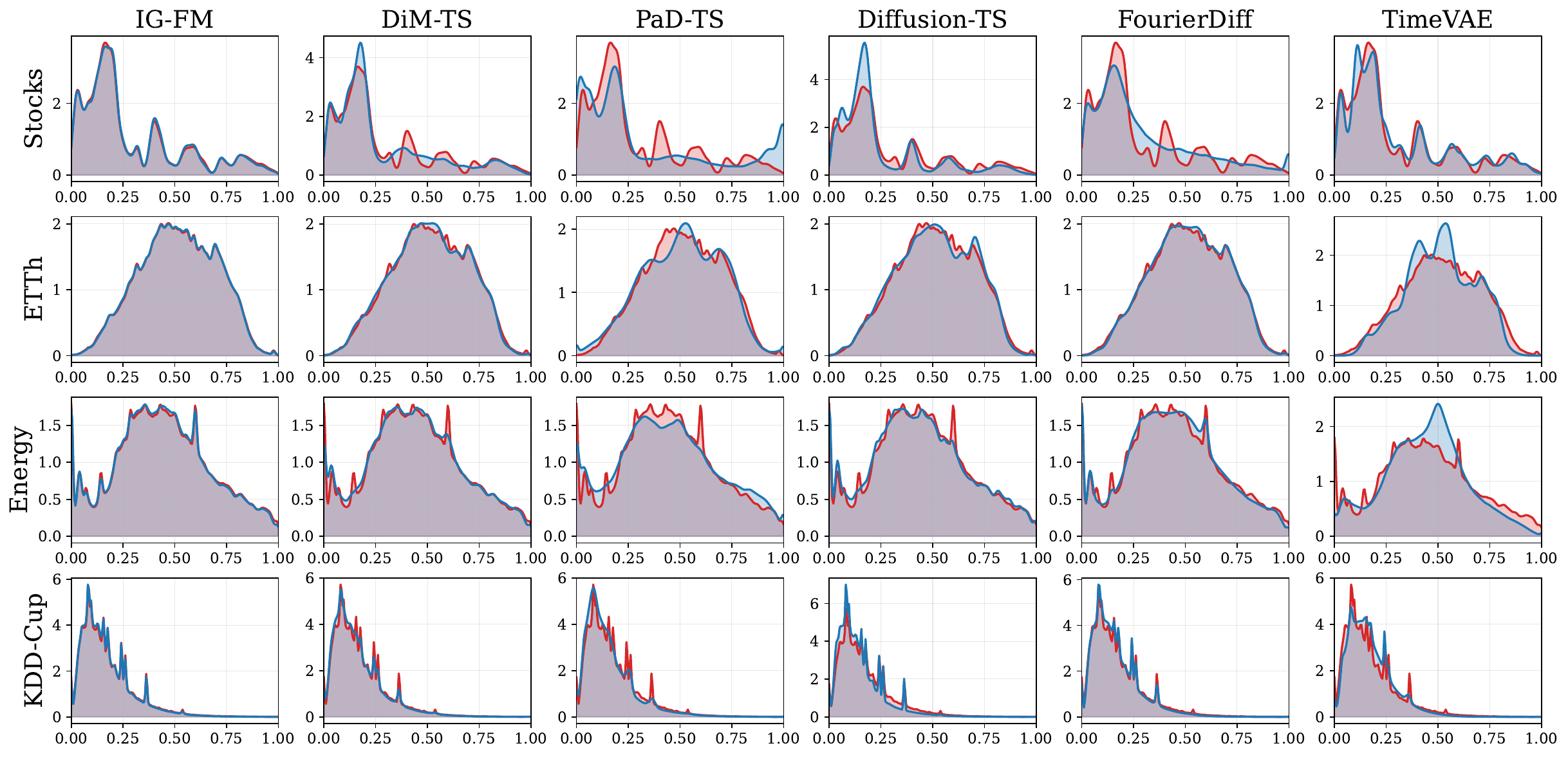}
  \caption{Pooled scalar-value KDE grid across all (dataset, baseline)
  cells. Each subplot pools all values across windows, time steps, and
  channels for real (\textcolor{red}{red}) and synthetic
  (\textcolor{blue}{blue}) samples.}
  \vspace{-2ex}
  \label{fig:kde_grid}
\end{figure*}

\noindent\textbf{Statistical property preservation.}
\autoref{fig:feature-pop} shows that the advantage is not concentrated on a single diagnostic. 
Its polygon stays close to the outer hexagon across both feature-level axes (MDD, ACD, SD, KD) and population-level axes (VDS, FDDS), 
which means the improvement is not just a representation-level effect captured by C-FID. 
The generated samples also preserve temporal autocorrelation, tail behavior, value population, and cross-channel
dependency population more uniformly than the baselines.

\noindent\textbf{High-dimensional dependency structure.}
The radar panels provide additional evidence for where the gap between
methods becomes larger on Energy and KDD-Cup. On Stocks and ETTh, the polygons are
relatively clustered because the datasets have fewer channels and several
baselines can match either marginal statistics or short-range temporal
structure. On the high-dimensional datasets, DiffWave and TimeVAE obtain
lower normalized scores on MDD, ACD, VDS, and FDDS,
indicating that their errors involve both pointwise value mismatch and
population-level dependency mismatch. DiM-TS and PaD-TS mitigate this
effect, but \igfm{} remains closest to the outer envelope. This pattern
supports the role of masked conditional training: by repeatedly
conditioning on partially observed channels and time steps, the model is
encouraged to learn how features co-vary across the whole population,
rather than only matching individual windows.

\subsection{Distributional Visualizations}
\label{subsec:tsne-kde}

Following previous visualization protocols, we compare real and synthetic
samples with t-SNE and pooled KDE. These visualizations are not used as
independent rankings, but as qualitative evidence for the distributional
patterns summarized by the quantitative metrics.

\noindent\textbf{Latent-space overlap.}
\autoref{fig:tsne_grid} flattens each multivariate window and maps real
and synthetic windows jointly into a two-dimensional t-SNE space. Better
models produce synthetic point clouds that overlap the real-data support,
whereas weaker baselines exhibit shifted centroids or compressed support.
These patterns are consistent with the C-FID and Corr. scores, 
since both metrics are sensitive to representation-level mismatch and dependency distortion.

\noindent\textbf{Pooled value-density alignment.}
\autoref{fig:kde_grid} compares global scalar-value distributions pooled
over windows, time steps, and channels. Most methods match the bulk of this
density, while the tails remain harder to preserve. This coarse check
complements the feature-level radar in \autoref{fig:feature-pop}.

\subsection{Model Size and Runtime Cost}
\label{subsec:efficiency}
\begin{table}[t]
\centering
\caption{Model size and runtime cost (second per 1k training steps and 500 sampling windows) on the Energy dataset (length~64).}
\label{tab:efficiency}
\setlength{\tabcolsep}{6pt}
\begin{tabular}{lcccc}
\toprule
Method & Size (M) & Train (s/1k) & Sample (s/500) & C-FID \\
\midrule
Diffusion-TS & 1.17 & 120.5 & 80.64 & 0.1318 \\
FourierDiff & 3.77 & 18.5 & 35.26 & 0.1960 \\
PaD-TS & 2.32 & 86.9 & 7.04 & 0.0643 \\
DiM-TS & 10.29 & 404.5 & 46.64 & 0.0315 \\
IG-FM & 6.50 & 25.3 & 4.67 & 0.0221 \\
\bottomrule
\vspace{-4ex}
\end{tabular}
\end{table}

\autoref{tab:efficiency} reports model size, training cost, sampling cost, 
and generation quality for \igfm{} and the four strongest baselines on a single NVIDIA~L40S. 
`Train' denotes the time cost for $1{,}000$ training iterations with a batch size of $64$, 
and `Sample' denotes the wall-clock time to generate $500$ windows. 
Each method is evaluated using its own per-dataset configuration.
We report the results on Energy in the main text, 
the same trend is observed on the remaining datasets.

\igfm{} provides a favorable quality-efficiency trade-off. Its $200$-step
flow-matching sampler generates $500$ windows in $4.7$s, compared with
$46.6$s for DiM-TS and $80.6$s for Diffusion-TS. The training cost is also
substantially lower than that of DiM-TS ($25.3$ vs.\ $404.5$s per $1{,}000$
iterations), while \igfm{} achieves the best Context-FID among the compared
methods. These results suggest that the imputation-guided auxiliary objective
improves sample quality without introducing additional inference-time
complexity, since sampling uses only the unconditional generation branch.

The parameter count of \igfm{} is not the smallest among the compared methods,
as the backbone capacity scales with the dimensionality of the dataset.
Nevertheless, on Energy, \igfm{} remains smaller than DiM-TS ($6.5$M vs. $10.3$M parameters) 
while being more efficient in both training and sampling.
This indicates that the observed gains are not obtained by simply increasing model size, 
but by using the auxiliary masked training signal more effectively.

\section{Conclusion}
\label{sec:conclusion}

We presented \igfm{}, an imputation-guided flow-matching framework for
multivariate time-series generation. By constructing masked conditional
views from complete training windows, \igfm{} provides dependency-aware
supervision to the same velocity model used for unconditional sampling,
without adding a frequency-domain loss or a dedicated channel-wise
inference module.

Experiments on four public benchmarks show that \igfm{} improves
distributional fidelity, dependency preservation, and long-horizon
generation quality over representative generative baselines. Additional
feature-level, population-level, and distributional analyses further
indicate that the gains are not concentrated on a single metric. Future
work will extend this idea to irregular sampling, real missingness, and
domain-specific conditioning settings.

\section*{AI-Generated Content Acknowledgement}
The authors used ChatGPT solely for grammar checking and
language polishing during manuscript preparation. The authors
are fully responsible for the content of this manuscript.
\bibliographystyle{IEEEtranBST2/IEEEtran}
\bibliography{references}

\end{document}